\documentclass[conference]{IEEEtran}
\usepackage{times}
\usepackage{amsmath,amssymb}
\usepackage{xcolor}
\usepackage{graphicx,booktabs,array,multirow,multicol,etoolbox,balance}
\raggedcolumns
\usepackage{capt-of}
\usepackage[numbers]{natbib}
\usepackage[bookmarks=true,hidelinks,hyperfootnotes=false]{hyperref}
\newcommand{\projectname}{\textbf{\texttt{BoT}}}
\newcommand{\benchmarkname}{\textbf{\texttt{BoTBench}}}
\newcommand{\systemname}{\textbf{\texttt{BoTSys}}}
\hypersetup{pdftitle={Body-of-Thought: Benchmarking Agentic Programming with Whole-body Physical Reasoning},pdfauthor={Bowen Li, Ziyong Ma, Yifan Lin, Jonathan Li, Zihan Wang, Carlton Cort, Mohammad Shaheer, Samuel J Chew, Xinyao Li, Mayank Mishra, Alexis Yihong Hao, Shibo Zhao, Yuheng Qiu, Wenshan Wang, Deva Ramanan, Shaswot Shresthamali, Narishige Abe, Guanya Shi, Sebastian Scherer},pdfsubject={Whole-body physical reasoning},pdfkeywords={robotics, humanoids, coding agents}}
\newcounter{RNum}

\newcommand{\fref}[1]{Figure~\ref{#1}}

\newcommand{\tref}[1]{Table~\ref{#1}}

\newcommand{\myparagraph}[1]{\noindent\textbf{#1}~}

\newcommand{\yes}{\ensuremath{\checkmark}}
\newcommand{\no}{\ensuremath{\times}}

\newcommand{\widepage}{\clearpage\nobalance\onecolumn\noindent\begin{minipage}{\textwidth}}
\newcommand{\widepageend}{\end{minipage}}

\title{Body-of-Thought: Benchmarking Agentic Programming with Whole-body Physical Reasoning}
\definecolor{authorpurple}{rgb}{0.288,0.1196,0.7}
\newcommand{\authorname}[3][]{%
  \textcolor{authorpurple}{\ifstrempty{#1}{#2}{\href{#1}{#2}}}\textsuperscript{#3}}
\newcommand{\affiliation}[3]{\textsuperscript{#1}\href{#2}{#3}}
\author{\normalfont
  \authorname[https://jaraxxus-me.github.io/]{Bowen Li}{1,*},\,
  \authorname[https://ziyongma.github.io/]{Ziyong Ma}{1,*},\,
  \authorname[https://theairlab.org/team/yifan_lin/]{Yifan Lin}{1,2,*},\,
  \authorname{Jonathan Li}{1},\,
  \authorname[https://www.z1hanw.com/]{Zihan Wang}{3},\,
  \authorname[https://www.linkedin.com/in/carlton-cort]{Carlton Cort}{1},\\[1pt]
  \authorname{Mohammad Shaheer}{1},\,
  \authorname{Samuel J Chew}{1},\,
  \authorname[https://lixinyao11.github.io/]{Xinyao Li}{1},\,
  \authorname[https://mmayank74567.github.io/]{Mayank Mishra}{1},\,
  \authorname{Alexis Yihong Hao}{1},\\[1pt]
  \authorname[https://shibowing.github.io/]{Shibo Zhao}{1},\,
  \authorname[https://yuhengqiu.com/]{Yuheng Qiu}{1},\,
  \authorname[https://theairlab.org/team/wenshan/]{Wenshan Wang}{1},\,
  \authorname[https://www.cs.cmu.edu/~deva/]{Deva Ramanan}{1},\\[1pt]
  \authorname[https://shaswot.com/]{Shaswot Shresthamali}{4},\,
  \authorname{Narishige Abe}{4},\,
  \authorname[https://www.gshi.me/]{Guanya Shi}{1},\,
  \authorname[https://www.ri.cmu.edu/ri-faculty/sebastian-scherer/]{Sebastian Scherer}{1}\\[4pt]
  \small
  \affiliation{1}{https://www.cmu.edu/}{Carnegie Mellon University},\quad
  \affiliation{2}{https://www.utoronto.ca/}{University of Toronto},\quad
  \affiliation{3}{https://www.berkeley.edu/}{UC Berkeley},\quad
  \affiliation{4}{https://www.fujitsu.com/}{Fujitsu}}
\makeatletter
\apptocmd\@maketitle{\overview\par}{}{}
\makeatother
\newcommand{\overview}{%
\centering\noindent
\includegraphics[width=0.82\textwidth]{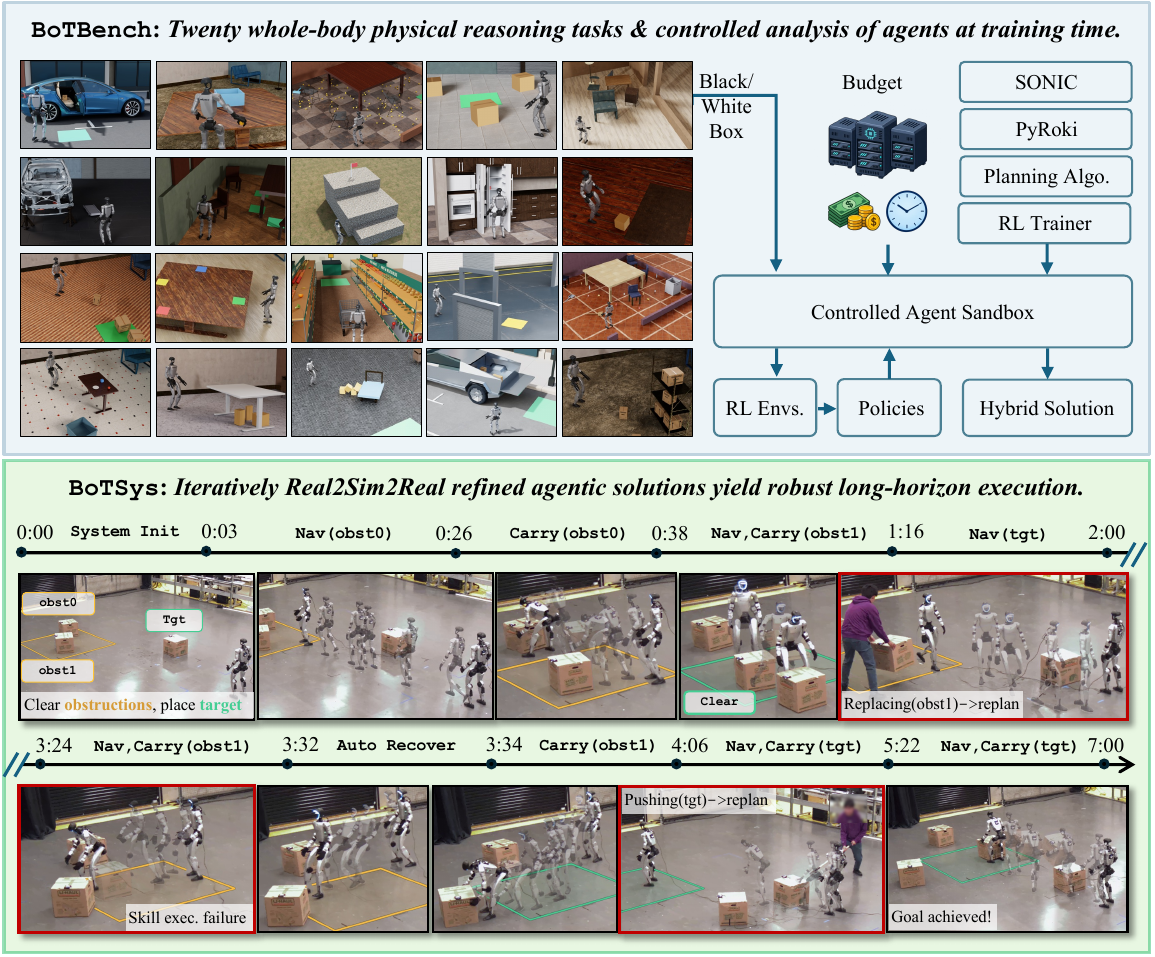}
\captionof{figure}{\textbf{Body-of-Thought.} Top: \benchmarkname{} comprises 20 long-horizon whole-body physical reasoning tasks and controlled analysis of agents; Bottom: \systemname{} provides the deployment system architecture for agents to continually refine the solutions via iterative real feedback loops.}
\label{fig:overview}
\par\vspace{-8pt}}

\begin{document}
\maketitle
\begingroup
\renewcommand{\thefootnote}{}
\footnotetext{$^*$These authors contribute equally to this work.}
\footnotetext{Corresponds to: \href{mailto:basti@andrew.cmu.edu}{\nolinkurl{basti@andrew.cmu.edu}}, \href{mailto:bowenli2@andrew.cmu.edu}{\nolinkurl{bowenli2@andrew.cmu.edu}}.}
\endgroup
\setcounter{figure}{1}
\begin{abstract}
While large language model (LLM)-based coding agents show promise in robotic manipulation, their whole-body physical reasoning capabilities remain poorly understood.
We introduce Body-of-Thought (\projectname{}), an integrated benchmark (\benchmarkname{}) and deployment framework (\systemname{}) examining how coding agents rely on control abstractions at training time and adapt via real-world execution feedback at test time.
\benchmarkname{} comprises 20 humanoid task domains involving coupled spatial, geometric, and dynamic constraints, non-prehensile manipulation, and tool use. 
Evaluating agents under a fixed budget across varying access to tools, abstractions, and simulator source code, we find they can compose whole-body skills with strong motion controllers and show promise in synthesizing new, end-to-end controllers.
Yet, physical generalization and contact-rich interaction remain challenging.
On hardware, \systemname{}—a modular ROS2 stack for the Unitree G1—closes the physical generalization gap by using real feedback to iteratively guide simulation refinement, solution revision, and redeployment. 
Hardware experiments show that this iterative test-time refinement is critical for long-horizon whole-body reasoning in the real world.
Project website: \url{https://jaraxxus-me.github.io/BoTBench/}.
\end{abstract}

\section{Introduction}

An LLM-based agent may propose a plausible strategy for retrieving boxes from beneath a table, yet executing it on a humanoid requires coordinating approach, posture, balance, and contact. 
These decisions are tightly coupled: clearing a passage may obstruct a later reach, while a useful hand trajectory may require an unstable stance. 
Whole-body physical reasoning must therefore connect task-level intent with spatial constraint and contact dynamics.

Coding agents can synthesize, test, and refine behavior programs for tabletop and mobile manipulation using execution feedback~\cite{fu2026capx,shen2026embodiedswe,agentic_tamp}.
This progress raises a central question: \emph{how far does agentic physical reasoning extend when execution requires coordinating a dynamically balanced body?}
Existing benchmarks examine complementary facets of embodied reasoning~(\tref{tab:comparison}): KinDER features physical reasoning for low degree-of-freedom robots in simulation~\cite{kinder,agentic_tamp}, CaP-X studies agents' dependence on supplied abstractions~\cite{fu2026capx}, yet they provide limited coverage of whole-body coordination and balance.
Humanoid benchmarks primarily emphasize short-horizon skill learning~\cite{sferrazza2024humanoidbench,chernyadev2024bigym,humanoidarena,simple}.
Understanding and advancing agentic whole-body reasoning requires both a controlled analysis of how agents depend on control abstractions in simulation and a closed-loop hardware system for iterative adaptation grounded in real-world execution feedback.

We introduce Body-of-Thought (\projectname{}), an integrated framework comprising the simulation benchmark \benchmarkname{} and the real-world deployment system \systemname{}.
Inspired by KinDER~\cite{kinder,agentic_tamp}, \benchmarkname{} spans 20 task domains for a 43-joint humanoid, combining long horizons, sparse feedback, and coupled spatial, geometric, and dynamic constraints.
Tasks encompass non-prehensile manipulation and tool use—from retrieving objects beneath tables and rearranging confined shelves to sweeping while maintaining floor contact.
Within a fixed-budget sandbox, \benchmarkname{} evaluates \textit{training-time} physical reasoning as agents synthesize programs and planners, specify reinforcement learning environments, or generate reference motions for policy training.
Across black-box and white-box simulator tracks, controlled variations in available tools and control abstractions investigate which representations agents rely on most.
Our analysis reveals that agents depend mostly on a generalizable low-level controller~\cite{luo2026sonic} to compose modular skills combining planning~\cite{agentic_tamp} with control.
Agents also show promise in synthesizing new end-to-end controllers; however, their solutions tend to overfit the simulated physical environment, limiting the generalization to the real world.

To address this problem, we further investigate \textit{test-time} reasoning on physical hardware.
\systemname{} provides a modular ROS2 stack, supporting closed-loop continual solution adaptation on a Unitree G1.
Rather than relying on zero-shot sim2real transfer, \systemname{} enables an iterative real-to-sim-to-real loop in which agents use real execution feedback to guide simulation refinement, solution revision, and redeployment.
We evaluate two coding agents using \systemname{} on a challenging long-horizon loco-manipulation task.
Hardware experiments show that, with carefully defined system interfaces, iterative test-time refinement from real execution feedback is critical for enabling agents to reason, plan, and adapt simulation-developed solutions over long horizons.
Together, \benchmarkname{} and \systemname{} connect controlled training-time evaluation with test-time reasoning grounded in physical interaction.

\begin{table}[t]
\centering
\caption{\textbf{Feature comparison.} Controlled agent tools denotes analysis with red-teamed agentic sandboxes. Long-horizon tasks require $>3{,}000$ low-level control steps.}
\label{tab:comparison}
\footnotesize
\setlength{\tabcolsep}{1pt}
\begin{tabular*}{\columnwidth}{@{\extracolsep{\fill}}lcccc@{}}
\toprule
Benchmark & \shortstack{Whole-body\\tasks} & \shortstack{Controlled\\agent tools} & \shortstack{Humanoid\\robot system} & \shortstack{Long-\\horizon}\\
\midrule
KinDER~\cite{kinder,agentic_tamp} & 0 & \no & \no & \yes\\
EmbodiedSWE~\cite{shen2026embodiedswe} & 3 & \yes & \no & \yes\\
RoboVerse~\cite{roboverse} & 8 & \no & \yes & \no\\
CaP-Bench~\cite{fu2026capx} & 0 & \yes & \no & \no\\
\midrule
BiGym 2.0~\cite{zhang2026bigym2} & 40 & \yes & \no & \no\\
HumanoidArena~\cite{humanoidarena} & 9 & \no & \yes & \no\\
\midrule
\textbf{\projectname{} (ours)} & 20 & \yes & \yes & \yes\\
\bottomrule
\end{tabular*}
\vspace{-0.5cm}
\end{table}%
\section{Related Work}
Physical reasoning refers to the ability to solve long-horizon embodied tasks involving spatial and geometric constraints, non-prehensile manipulation, and tool use~\cite{kinder}.
Recent studies show that LLM-based coding agents set the state of the art on these problems across 2D, tabletop, and mobile manipulation domains~\cite{agentic_tamp}, synthesizing complex skills by tightly coupling perception and planning~\cite{lu2026aspire,fu2026capx}.
This progress motivates investigating whether agentic physical reasoning can extend to whole-body humanoid tasks, where decision-making must also coordinate dynamic balance under contact.
Existing humanoid benchmarks, however, primarily evaluate low-level motor control and skill learning over short horizons~\cite{sferrazza2024humanoidbench,chernyadev2024bigym,humanoidarena,simple,zhang2026bigym2}.
Furthermore, most open-source humanoid deployment stacks are designed only to execute a fixed, short-horizon policy~\cite{luo2026sonic,wang2026prism}, lacking the modular interfaces and execution-feedback loops required to support continual adaptation of long-horizon whole-body solutions on hardware.
\projectname{} bridges both gaps: \benchmarkname{} combines long-horizon physical reasoning with whole-body humanoid dynamics, while \systemname{} provides a closed-loop architecture for iterative real-to-sim-to-real refinement on a physical robot.

\begin{figure*}[!t]
    \centering
    \newcommand{\panelheight}{0.85\columnwidth}
    \begin{minipage}[t]{\columnwidth}
        \centering
        \vspace{0pt}
        \includegraphics[trim=0 -28bp 0 0,height=\panelheight]{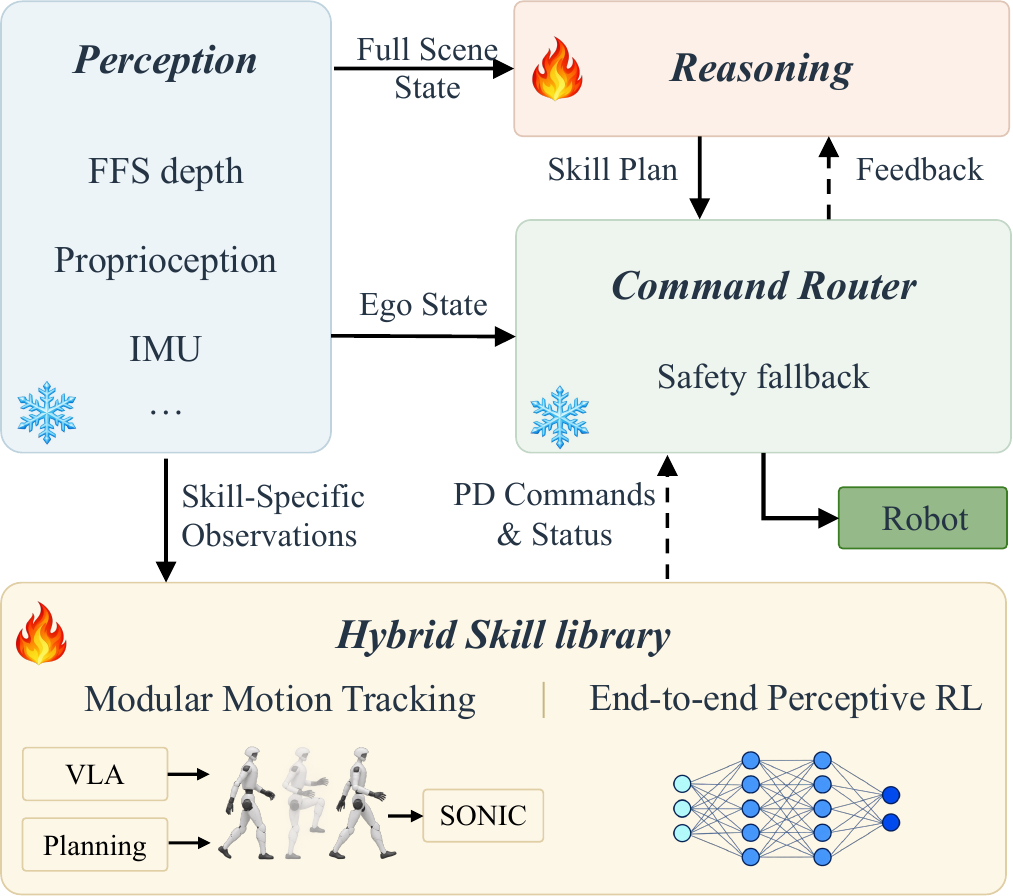}
        \caption{\textbf{\systemname{} execution architecture.} Fixed perception and a shared command router connect agent-editable reasoning and hybrid skills to robot control, with execution feedback supporting replanning and recovery.}
        \label{fig:ros2-system}
    \end{minipage}\hfill
    \begin{minipage}[t]{\columnwidth}
        \centering
        \vspace{0pt}
        \includegraphics[trim=0 11bp 0 2bp,clip,height=\panelheight]{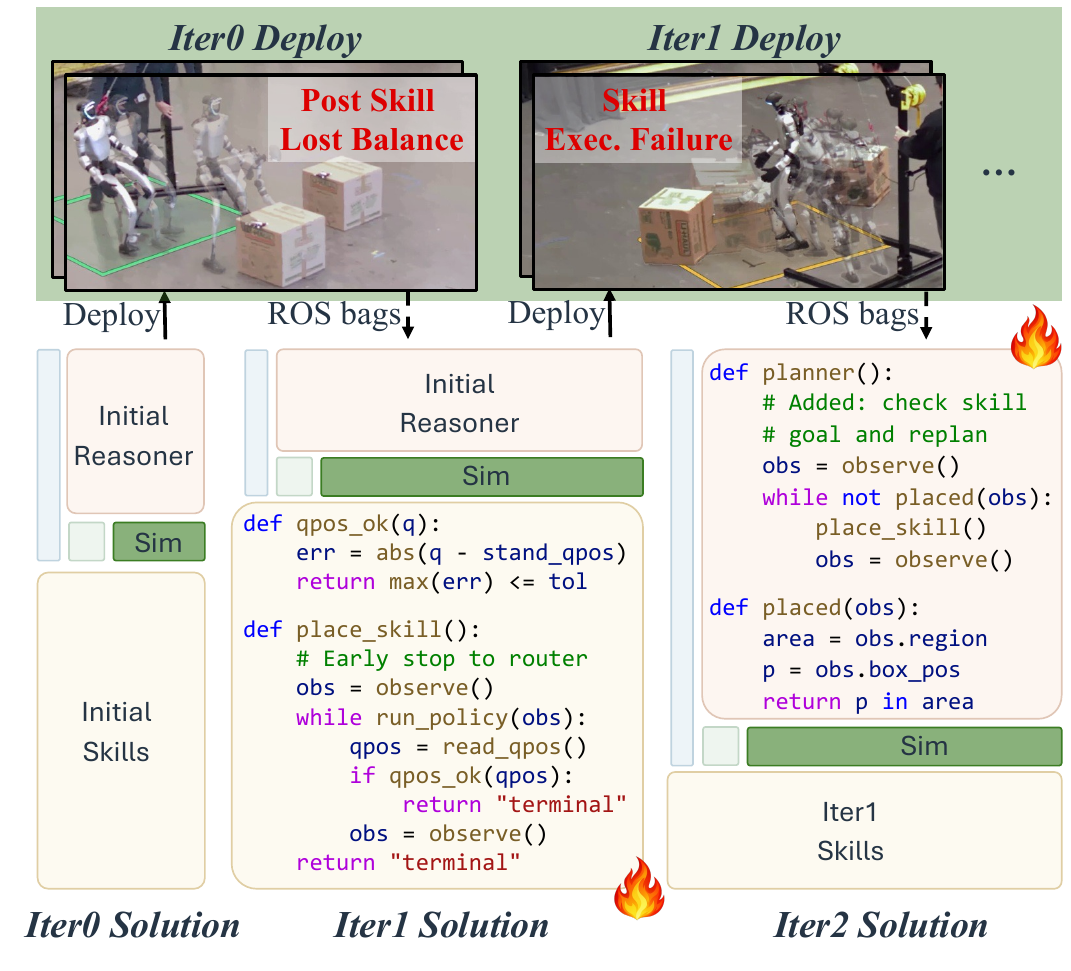}
        \caption{\textbf{Iterative real-to-sim-to-real evaluation.} Agents use ROS bags from physical rollouts to revise simulated environments, reasoning programs, and hybrid skills, then test and redeploy successive solutions through \systemname{}.}
        \label{fig:iterative-real2sim2real}
    \end{minipage}
    \vspace{-0.3cm}
\end{figure*}%
\section{\benchmarkname{} and Simulated Evaluation}
\label{sec:design}

\myparagraph{Task Domains.}
\benchmarkname{} follows KinDER's task-design principles~\cite{kinder}, coupling spatial, geometric, and dynamic reasoning with humanoid stance, reach, balance, and contact.
Domains span rearrangement, transport, sweeping, climbing, and tossing, including non-prehensile manipulation and tool use.
The initial states for all the tasks are shown in \fref{fig:overview}.
In practice, we use IsaacLab~\cite{mittal2025isaac} to implement these tasks.

\myparagraph{Problem Formulation.}
\label{sec:tracks}
Following prior work~\cite{agentic_tamp}, we consider finite-horizon, goal-directed Markov decision processes (MDPs).
Each environment comprises a task description $d$ and an MDP $\mathcal{M}=\langle\mathcal{S},\mathcal{A},P,\rho^\mathrm{init},R,H\rangle$, where $\mathcal{S}$ is the state space, $\mathcal{A}$ is the 43-dimensional action space, $P$ is the transition dynamics, $\rho^\mathrm{init}$ is the initial-state distribution, $R$ is the reward function, and $H$ is the episode horizon.\footnote{The current experiments use privileged low-dimensional state observations. \benchmarkname{} also supports rendered observations.}
Episodes begin from states sampled from $\rho^\mathrm{init}$ and receive a reward of $+1$ upon first reaching the goal within $H$ steps, and zero otherwise.
A generated solution defines a policy $\pi$ that outputs actions using the state--action history, allowing programs to maintain memory and adapt to execution feedback.
We analyze training-time physical reasoning in two settings.
In the \textit{white-box} track, agents may inspect task implementations to understand their structures and the explicit goal function.
In the \textit{black-box} track, agents interact through an API without access to environment implementations and must infer task structure and goal from observations, execution feedback, and the description.
Agents develop solutions in simulation; the solutions are then frozen and evaluated on held-out configurations.

\myparagraph{Controlled Approaches.}
To characterize agents' capabilities and dependence on supplied abstractions and tools, we compare five configurations under the same setting:

\noindent\emph{A0: Direct Control.} The agent writes joint-control programs without pretrained controller policies.

\noindent\emph{A1: SONIC WBT.} A0 is augmented with SONIC whole-body motion tracking~\cite{luo2026sonic} and G1 inverse kinematics.

\noindent\emph{A2: SONIC WBT + Motion Planner.} A1 is augmented with a whole-body motion planner.

\noindent\emph{A3: General RL.} A2 is augmented with a skill-composition interface and a PPO training tool.
The agent can specify training environments, rewards, observations, termination conditions, curricula, and PPO settings to learn new controllers.

\noindent\emph{A4: Motion RL.} A2 is augmented with the same skill interface as A3 but a fixed motion-tracking training recipe. The agent supplies body (and optional object) reference trajectories; all other trainer settings remain fixed.

Comparisons among \textit{A0--A2} characterize how pretrained tracking and locomotion capabilities affect agent performance.
\textit{A3} and \textit{A4} examine two routes to end-to-end controller synthesis: designing an RL training setup and generating reference trajectories for a fixed trainer.
Across all configurations, agents must also construct high-level reasoning programs that compose the available motion capabilities~\cite{agentic_tamp}.
We design configuration-specific filesystems in the agentic sandbox to restrict access to the models, tools, and infrastructure.

\begin{figure*}[!t]
\centering
\includegraphics[width=\textwidth]{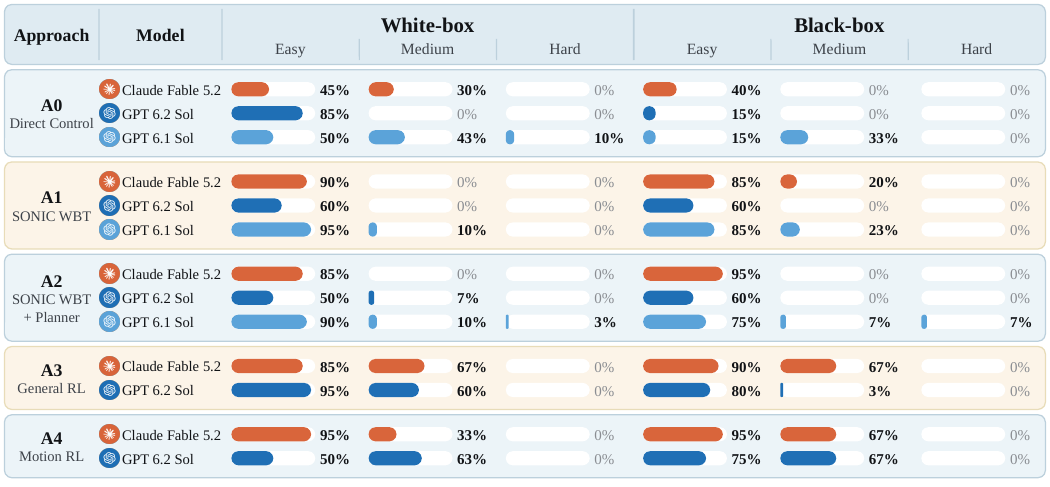}
\caption{\textbf{IsaacLab success by task difficulty.} Success rate on 10 unseen configurations per environment, pooled by difficulty.}
\label{fig:success-by-difficulty}
\end{figure*}

\section{\systemname{} and Real Evaluation}
\myparagraph{Key Challenges and System Overview.}
Deploying whole-body reasoning solutions on hardware poses three challenges: (1) \textit{asynchronous execution} across planning and control frequencies, (2) \textit{heterogeneous skills} with distinct observation interfaces across modular~\cite{halo2026,luo2026sonic} and end-to-end RL~\cite{wang2026prism}, and (3) a \textit{large sim-to-real gap}.
\systemname{} (\fref{fig:ros2-system}) addresses the first two by decoupling task-agnostic router and perception nodes from the task-specific hybrid skill library and reasoning nodes, while closing the sim-to-real gap through iterative refinement from real execution feedback.

\myparagraph{Router and Perception.}
The router and perception services are task-agnostic and read-only to agents, preserving hardware interfaces and safety guarantees across revisions.
Perception services publish standardized raw sensor observations, state estimates, and intermediate outputs from perception models, while the router synchronizes asynchronous planner and controller outputs, interfaces directly with robot hardware, and enforces emergency stops and fallback policies.

\myparagraph{Hybrid Skill Library and Reasoning.}
A skill is a parameterized behavior $\sigma(\theta)$ with continuous arguments $\theta$ (e.g., target poses).
To accommodate agents' ability to compose modular perception-control pipelines and synthesize end-to-end RL policies, \systemname{}'s skill library unifies both under a common output interface (PD targets to the router) while supporting skill-specific observation inputs.
The reasoning node -- a task-specific program -- selects skills and parameters $\theta$ from real-time perception and execution history.
Together, both modules mirror agent solutions from \benchmarkname{} and remain continually editable on hardware at \textit{test-time}.

\myparagraph{Iterative Real-to-Sim-to-Real Evaluation.}
The carefully designed modular interface in \systemname{} allows us to bridge the physical generalization gap we observe in simulation.
To this end, we further evaluate agents in a closed-loop real-to-sim-to-real protocol (\fref{fig:iterative-real2sim2real})\footnote{In the preliminary experiments, we assume privileged object assets and low-dimensional motion-capture (mocap) states; \systemname{} will be extended to support perception on raw sensory data.}.
Starting from their initial \benchmarkname{} (\textit{white-box track}) solutions, agents iteratively augment simulation with events reflecting observed hardware failures, validate updated skill and reasoning code against the fixed router and perception services, and execute $N$ Unitree G1 rollouts recorded as ROS bags.
For instance (\fref{fig:iterative-real2sim2real}), when a pretrained carrying RL skill loses balance after placement in the real world, the agent injects external disturbance forces in simulation to match real dynamics, adds early-stop logic, and stress-tests the revised skill before redeployment; agents also synthesize replanning logic following skill failures.
%



\section{Experiments}
\label{sec:experiments}
Our preliminary experiments investigate four questions:

\noindent\textbf{Q1:}
To what extent do agents depend on the given controller~\cite{luo2026sonic} to solve whole-body reasoning tasks?

\noindent\textbf{Q2:}
Do the solutions generalize across physical dynamics?

\noindent\textbf{Q3:}
Can agents leverage RL trainers to train new policies?

\noindent\textbf{Q4:}
How critical is iterative real-world refinement?

\subsection{Implementation Details}
\label{sec:implementation}
\myparagraph{Hardware, Budget, and Evaluation:}
All runs execute on an eight-GPU NVIDIA H200 node across three frontier LLM backends: GPT 6.2 Sol, Claude Fable 5.2, and GPT 6.1 Sol.
Hardware evaluations use a Unitree G1 humanoid with OptiTrack motion capture providing privileged states.
Each method receives a 48-hour wall-clock budget and a \$20 token budget.
The synthesized solutions are frozen and evaluated across 10 unseen initial state configurations.

\myparagraph{Environments:} We evaluate eight of the twenty tasks, spanning three difficulty tiers:
\textit{easy} tasks involve geometric and dynamic constraints solvable via planning with whole-body motion tracking;
\textit{medium} tasks add single-object whole-body loco-manipulation; and
\textit{hard} tasks require multi-object non-prehensile manipulation or tool use:

\noindent\emph{Tossing (easy).} Toss a reachable ball into a bin beyond reach.

\noindent\emph{Obstructions (easy).} Place a target box on a marked platform amid movable obstruction boxes.

\noindent\emph{BoxOnTable (medium).} Lift a box from the floor and place it on a table.
The box could be under the table.

\noindent\emph{ChairRearrangement (medium).} Rearrange all chairs into a destination region in constrained space.

\noindent\emph{Climbing (medium).} Climb a staircase of $3\sim5$ tall blocks.

\noindent\emph{ObjectsInBasket (hard).} Move objects on a table into a basket; some are hard to grasp and must be pushed.

\noindent\emph{DustToBin (hard).} Sweep scattered floor litter into a waste bin, with a broom and dustpan available.

\noindent\emph{FridgeRearrange (hard).} Rearrange objects in a fridge. The objects have various geometries and might not be graspable.

\begin{figure}[!t]
\centering
\includegraphics[width=\columnwidth]{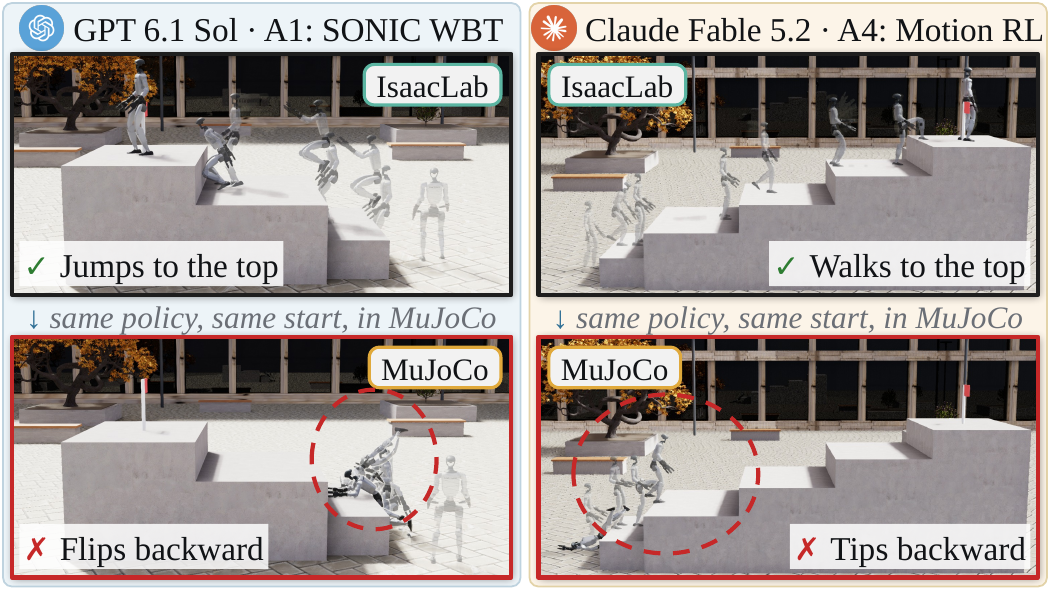}
\caption{\textbf{Physical generalization gap on Climbing.} The same frozen policy and initial state in IsaacLab (top) and zero-shot in MuJoCo (bottom).}
\label{fig:sim2sim}
\end{figure}

\begin{figure}[!t]
\centering
\includegraphics[width=\columnwidth]{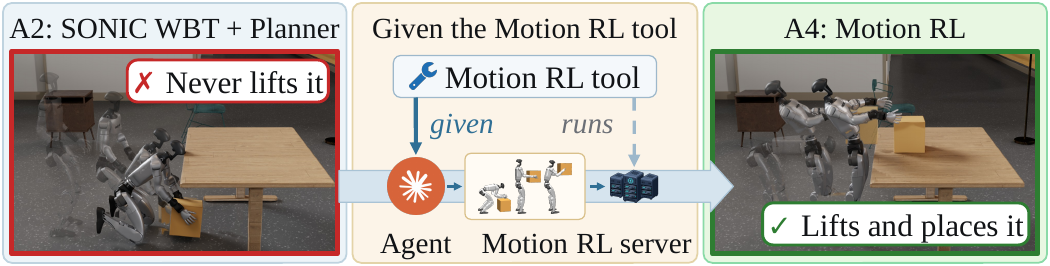}
\caption{\textbf{RL tools let agents build new skills.} On BoxOnTable, Claude Fable 5.2 with SONIC WBT and a planner (A2) never lifts the box; given the Motion RL tool (A4), it trains a skill that does.}
\label{fig:rl-tools}
\end{figure}

\subsection{Simulation Results in \benchmarkname{}}
\label{sec:empirical}
\myparagraph{Empirical results:}
\fref{fig:success-by-difficulty} reports IsaacLab success rates of A0--A4 for each LLM backend under white-box and black-box access.
In \textit{easy} environments, all agents reach at least 50\% success rate by synthesizing high-level reasoning programs paired with the supplied motion-tracking controller (when available).
In \textit{medium} environments, agents occasionally use the RL trainer to augment existing skills with new controllers.
In \textit{hard} environments -- which demand whole-body non-prehensile manipulation -- agents exhibit clear limitations.
Comparing the white-box and black-box tracks, we find that black-box access affects the GPT models more than Claude Fable 5.2, and that agent don't necessarily need environment source code to come up with a solution.

\myparagraph{Physical Generalization Gap:}
To test cross-physics generalization, we evaluate high-performing \textit{Climbing} solutions zero-shot in MuJoCo.
MuJoCo is excluded from the agents' learning sandbox.
As shown in \fref{fig:sim2sim}, \textit{A1} and \textit{A4} succeed in IsaacLab.
From the identical scene and robot state, both fail every MuJoCo episode.
Simulation-developed solutions thus need adaptation with real-world physical feedback (\textbf{Q2}).

\myparagraph{Utility of RL Controller Synthesis.}
Agents can also use the supplied RL trainer to synthesize new end-to-end controllers, beyond sequencing existing modules (\textbf{Q3}).
As shown in \fref{fig:rl-tools}, the supplied motion tracker~\cite{luo2026sonic} cannot lift the box in \textit{BoxOnTable} (\textit{A2}).
With the RL trainer, the agent designs a reference motion and trains a dedicated controller (\textit{A4}).
The trained skill lifts and places the box.

\subsection{Real Robot Results with \systemname{}}

\begin{figure}[!t]
    \centering
    \includegraphics[width=\linewidth]{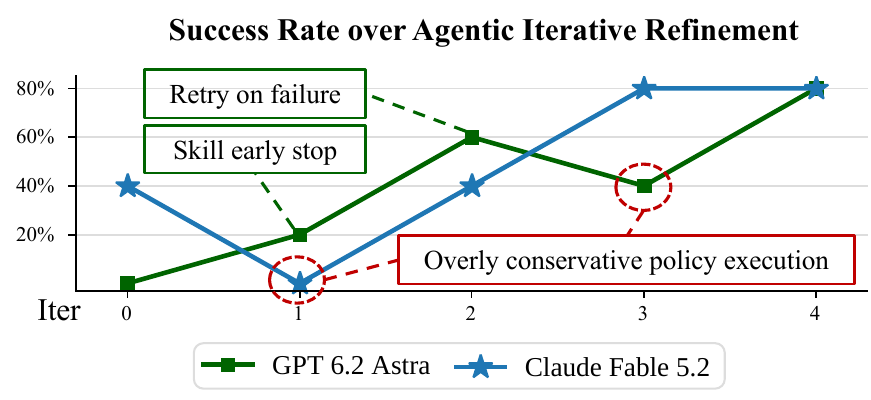}
    \caption{\textbf{Iterative real-to-sim-to-real results.} Initial solutions from GPT 6.2 Astra and Claude Fable 5.2 are both limited on real hardware, but they can reach 80\% success by iteration 4 with iterative refinement via \systemname{}.}
    \label{fig:iterative-results}
\end{figure}

We evaluate two agents on Obstructions with heavier boxes on hardware.
Each develops an initial solution in \benchmarkname{} using supplied
controllers~\cite{luo2026sonic,wang2026prism}. 
We deploy these solutions
at iteration~0 and run five hardware trials per agent per iteration.
Both agents initially struggle on hardware and reach 80\% success within
four refinement rounds (\fref{fig:iterative-results}, \fref{fig:iterative-real2sim2real}). 
The layered design
of \systemname{} lets agents revise task reasoning and hybrid skills while
keeping perception and command routing fixed. 
Success can drop between
rounds when agents respond to failures by tightening policy preconditions.

\subsection{Tentative Extension Plan}

\noindent\textbf{\benchmarkname{}.}
We will test whether customizable sim-to-real tools such as domain
randomization improve transfer to hardware. We will also provide perception
services and evaluate solutions that operate on raw sensor inputs.

\noindent\textbf{\systemname{}.}
We will add perception services and IMU odometry to support operation
without motion capture and evaluate iterative real-to-sim-to-real
refinement on two additional tasks.

\section{Discussion}

\myparagraph{Limitations.}
\benchmarkname{} currently provides no demonstrations, and our evaluation
does not cover vision-language methods. 
Evaluating imitation learning-based methods is our future work.
In \systemname{}, agents adapt
to hardware by revising programs while keeping control policies fixed.
An open question is whether agents can use physical execution feedback
to decide when and how to fine-tune those policies.

\myparagraph{Conclusions.}
\projectname{} combines controlled simulation experiments in
\benchmarkname{} with hardware evaluation in \systemname{} to study
agentic whole-body physical reasoning. 
In simulation, strong motion trackers are important for agents' success, and reinforcement learning tools enabled agents to train policies that supplied missing capabilities.
Yet, agent-generated solutions struggled to generalize across physical dynamics. 
To mitigate this, we further conduct iterative real-to-sim-to-real experiments supported by \systemname{}, where we show that continual refinements from real execution loops are critical to hardware deployment success.
Together, we believe \projectname{} represents a pivotal step towards understanding and improving agentic physical reasoning with whole-body humanoid robots.%
\section*{Acknowledgments}
The authors acknowledge the support of Fujitsu, under agreement number OSP00020653.
This work was supported by ABCI 3.0, which is provided by AIST and AIST Solutions. 
This work was supported by a hardware grant from Nvidia.
The authors would also like to express sincere gratitude to Prof. Tom Silver (Princeton University), Prof. Jiayuan Mao (University of Pennsylvania), and Jiashun Wang (Amazon) for their helpful discussions at the early stages of this work.
We finally would like to thank our three UniTree G1 robots for being reliable and robust after hundreds of failures and falls in our long-horizon stress tests.
\bibliographystyle{plainnat}
\bibliography{references}

@article{lu2026aspire,
  title={{ASPIRE: Agentic Skills Discovery for Robotics}},
  author={Lu, Runyu and Wu, Yubo and Kou, Ethan and Lin, Haotian and Fu, Letian and Xiao, Wenli and Mandlekar, Ajay and Xu, Yinzhen and Shi, Guanya and Goldberg, Ken and Chen, Ang and others},
  journal={arXiv preprint arXiv:2607.00272},
  year={2026}
}

@inproceedings{
    fu2026capx,
    title={{CaP-X: A Framework for Benchmarking and Improving Coding Agents for Robot Manipulation}},
    author={Letian Fu and Justin Yu and Karim El-Refai and Ethan Kou and Haoru Xue and Huang Huang and Wenli Xiao and Guanzhi Wang and Dantong Niu and Li Fei-Fei and Guanya Shi and Jiajun Wu and S. Shankar Sastry and Yuke Zhu and Ken Goldberg and Linxi Fan},
    booktitle={Proceedings of the International Conference on Machine Learning (ICML)},
    year={2026},
}

@inproceedings{kinder,
  title = {{KinDER: A Physical Reasoning Benchmark for Robot Learning and Planning}},
  author = {Yixuan Huang and Bowen Li and Vaibhav Saxena and Yichao Liang and Utkarsh Aashu Mishra and Liang Ji and Lihan Zha and Jimmy Wu and Nishanth Kumar and Sebastian Scherer and Danfei Xu and Tom Silver},
  booktitle = {Proceedings of Robotics: Science and Systems (RSS)},
  year      = {2026},
}

@article{shen2026embodiedswe,
  title={{EmbodiedSWE: Coding Agents for Long Horizon Dexterous Robotics}},
  author={Shen, Zeyu and You, Haoxiang and Liu, Yilang and Zheng, Zhicheng and Zha, Lihan and Yamazaki, Kashu and Zhang, Mingtong and Huang, Suning and Sun, Jiankai and Chen, Qianzhong and others},
  journal={arXiv preprint arXiv:2609.27308},
  year={2026}
}

@inproceedings{roboverse,
  title={{RoboVerse: A Unified Platform, Benchmark and Dataset for Scalable and Generalizable Robot Learning}},
  author={Haoran Geng and Feishi Wang and Songlin Wei and Yuyang Li and Bangjun Wang and Boshi An and Charlie Tianyue Cheng and Haozhe Lou and Peihao Li and Yen-Jen Wang and Yutong Liang and Dylan Goetting and Chaoyi Xu and Haozhe Chen and Yuxi Qian and Yiran Geng and Jiageng Mao and Weikang Wan and Mingtong Zhang and Jiangran Lyu and Siheng Zhao and Jiazhao Zhang and Jialiang Zhang and Chengyang Zhao and Haoran Lu and Yufei Ding and Ran Gong and Yuran Wang and Yuxuan Kuang and Ruihai Wu and Baoxiong Jia and Carlo Sferrazza and Hao Dong and Siyuan Huang and Yue Wang and Jitendra Malik and Pieter Abbeel},
  booktitle = {Proceedings of Robotics: Science and Systems (RSS)},
  year      = {2025},
}

@article{mittal2025isaac,
  title={{Isaac Lab: A GPU-Accelerated Simulation Framework for Multi-Modal Robot Learning}},
  author={Mittal, Mayank and Roth, Pascal and Tigue, James and Richard, Antoine and Zhang, Octi and Du, Peter and Serrano-Munoz, Antonio and Yao, Xinjie and Zurbr{\"u}gg, Ren{\'e} and Rudin, Nikita and others},
  journal={arXiv preprint arXiv:2511.04831},
  year={2025}
}

@inproceedings{sferrazza2024humanoidbench,
  title={{HumanoidBench: Simulated Humanoid Benchmark for Whole-Body Locomotion and Manipulation}},
  author={Sferrazza, Carmelo and Huang, Dun-Ming and Lin, Xingyu and Lee, Youngwoon and Abbeel, Pieter},
  booktitle = {Proceedings of Robotics: Science and Systems (RSS)},
  year      = {2024},
}

@inproceedings{chernyadev2024bigym,
  title={{BiGym: A Demo-Driven Mobile Bi-Manual Manipulation Benchmark}},
  author={Chernyadev, Nikita and Backshall, Nicholas and Ma, Xiao and Lu, Yunfan and Seo, Younggyo and James, Stephen},
  booktitle = {Proceedings of the Conference on Robot Learning (CoRL)},
  year      = {2025},
}

@article{zhang2026bigym2,
  title = {{BiGym 2.0: Benchmarking Learned and Agent-Developed Policies for Humanoid Household Manipulation}},
  author = {Zhang, Zexi and Zhu, Zecheng and Chen, Zidong and Tuya, Zulkhuu and James, Stephen},
  journal = {arXiv preprint arXiv:2610.07594},
  year = {2026}
}

@article{humanoidarena,
  title = {{HumanoidArena: Benchmarking Egocentric Hierarchical Whole-body Learning}},
  author = {Wang, Taowen and Xie, Zikang and Yang, Bin and Wang, Yunheng and Yuan, Zizhao and Fang, Yuetong and Feng, Yixiao and Wang, Yichi and Chen, Xingyu and Chen, Haodong and Wu, Qiwei and Xu, Weisheng and Chen, Lihan and Li, Lusong and Zeng, Zecui and Xu, Renjing},
  journal = {arXiv preprint arXiv:2606.17833},
  year = {2026}
}

@article{simple,
  title = {{SIMPLE: Simulation-Based Policy Learning and Evaluation for Humanoid Loco-manipulation}},
  author = {Wei, Songlin and Ni, Zhenhao and Liu, Jie and Zhao, Zhenyu and Ye, Junjie and Jing, Hongyi and Xia, Junkai and Liu, Xiawei and Leong, Michael and Heng, Liang and Huang, Di and Wang, Yue},
  journal = {arXiv preprint arXiv:2606.08278},
  year = {2026}
}

@article{halo2026,
  title={{Perceptive Humanoid Motion from Simulation}},
  author={Hu, Siyuan and Abuduweili, Abulikemu and Meng, Yue and Liu, Shipeng and Leboutet, Quentin and Chen, Chen and M{\"u}ller, Matthias and Koltun, Vladlen},
  journal={arXiv preprint arXiv:2611.06908},
  year={2026}
}

@article{agentic_tamp,
  title = {{Coding Agents for Generalized Task and Motion Planning Problems}},
  author = {Matteo Merler and Bowen Li and Josh Roy and Yichao Liang and Qianwei Wang and Yixuan Huang and Tom Silver},
  journal = {arXiv preprint arXiv:2609.30233},
  year = {2026}
}

@article{luo2026sonic,
  title={{SONIC: Supersizing Motion Tracking for Natural Humanoid Whole-Body Control}},
  author={Luo, Zhengyi and Yuan, Ye and Wang, Tingwu and Li, Chenran and Casta{\~n}eda, Fernando and Chen, Sirui and Cao, Zi-Ang and Li, Jiefeng and Minor, David and Ben, Qingwei and others},
  journal={Science Robotics},
  year={2026},
  volume={11},
  number={117},
  pages={eaed4592},
  doi={10.1126/scirobotics.aed4592},
}

@inproceedings{wang2026prism,
  title={{Counterfactual Video Generation Enables Scalable Humanoid Loco-Manipulation}},
  author={Wang, Zihan and Wu, Zhen and Abbeel, Pieter and Duan, Rocky and Malik, Jitendra and Sferrazza, Carmelo and Liu, C. Karen and Shi, Guanya and Kanazawa, Angjoo},
  booktitle={Proceedings of the Conference on Robot Learning (CoRL)},
  year={2026},
  eprint={2609.38172},
  archivePrefix={arXiv},
}
\end{document}